\documentclass[11pt,a4paper]{article}
\usepackage[margin=25mm,top=23mm,bottom=24mm,footskip=12mm]{geometry}
\usepackage{amsmath,amssymb,graphicx,booktabs,tabularx,enumitem,microtype,caption,placeins}
\usepackage{newtxtext,newtxmath}
\usepackage{xcolor,tikz}
\usepackage{iftex}
\usepackage[colorlinks=true,allcolors=blue!42!black,bookmarksnumbered]{hyperref}

\hypersetup{pdftitle={History-Guided Cross-Sensor Attention for Fault-Tolerant Robot State Estimation},pdfauthor={Tianqi Jiang, Ji Shi}}
\setlist{nosep,leftmargin=*}

\newcommand{\mdf}{\ensuremath{\alpha}\text{-MDF}}

\newcommand{\sub}[1]{\subsection{#1}}
\newcommand{\lead}[1]{\par\noindent\textbf{#1.}\enspace}
\newenvironment{results}[3]{\begin{table}[htbp]\centering\small\setlength{\tabcolsep}{4.5pt}\caption{#2}\label{tab:#1}\begin{tabular}{#3}\toprule}{\bottomrule\end{tabular}\end{table}}
\newcommand{\pairhead}{&\multicolumn{2}{c}{Joint MAE ($^\circ$)}&\multicolumn{2}{c}{End-effector MAE (cm)}&EE reduction\\
\cmidrule(lr){2-3}\cmidrule(lr){4-5}
Condition &\mdf{} & Ours &\mdf{} & Ours & (\%) $\uparrow$\\\midrule}

\begin{document}
\begin{center}
{\LARGE\bfseries History-Guided Cross-Sensor Attention\\[3pt]for Fault-Tolerant Robot State Estimation\par}
\vspace{7pt}
{\large\textbf{Tianqi Jiang}\textsuperscript{1}\qquad\textbf{Ji Shi}\textsuperscript{1,2$\dagger$}\par}
\vspace{0.2em}
{\normalsize\textsuperscript{1}\,Academy for Multidisciplinary Studies, Capital Normal University, Beijing, China\par}
{\normalsize\textsuperscript{2}\,Beijing National Center for Applied Mathematics, Capital Normal University, Beijing, China\par}
\small tianqijng@gmail.com\qquad shiji@cnu.edu.cn\qquad $^{\dagger}$Corresponding author
\end{center}

\begin{center}\vspace{-4pt}\textbf{Abstract}\vspace{-4pt}\end{center}
{\small\noindent
A frozen camera can keep showing a plausible robot pose long after the arm has moved. We propose a robot state estimator that uses observation history to adjust how much weight each sensor reading receives. The estimator compares joint angles inferred from one sensor with those inferred from other sensors at the current and earlier time steps. These comparisons guide two attention reads over stored observations, followed by a residual correction before decoding.
We injected faults during offline replay of simulated UR5 trajectories and recordings from a physical UR5 robot in the Berkeley AUTOLAB dataset. Across 24 single-sensor tests per dataset, our method reduced mean absolute error per end-effector coordinate by 75.8\% in simulation and 70.7\% on Berkeley relative to \mdf{}. Joint-angle and position errors also decreased during fault-free operation. With the same observation history, adding cross-sensor comparisons to within-sensor features reduced position error by 38.4\% in simulation under single-sensor faults. On Berkeley, however, our method had higher position error than \mdf{} for all three pairs of simultaneously frozen streams.\par
\smallskip\noindent\textbf{Keywords}\quad Robot state estimation, multimodal sensor fusion, sensor faults, temporal misalignment, cross-attention.\par}

\begin{center}
\includegraphics[width=.94\linewidth]{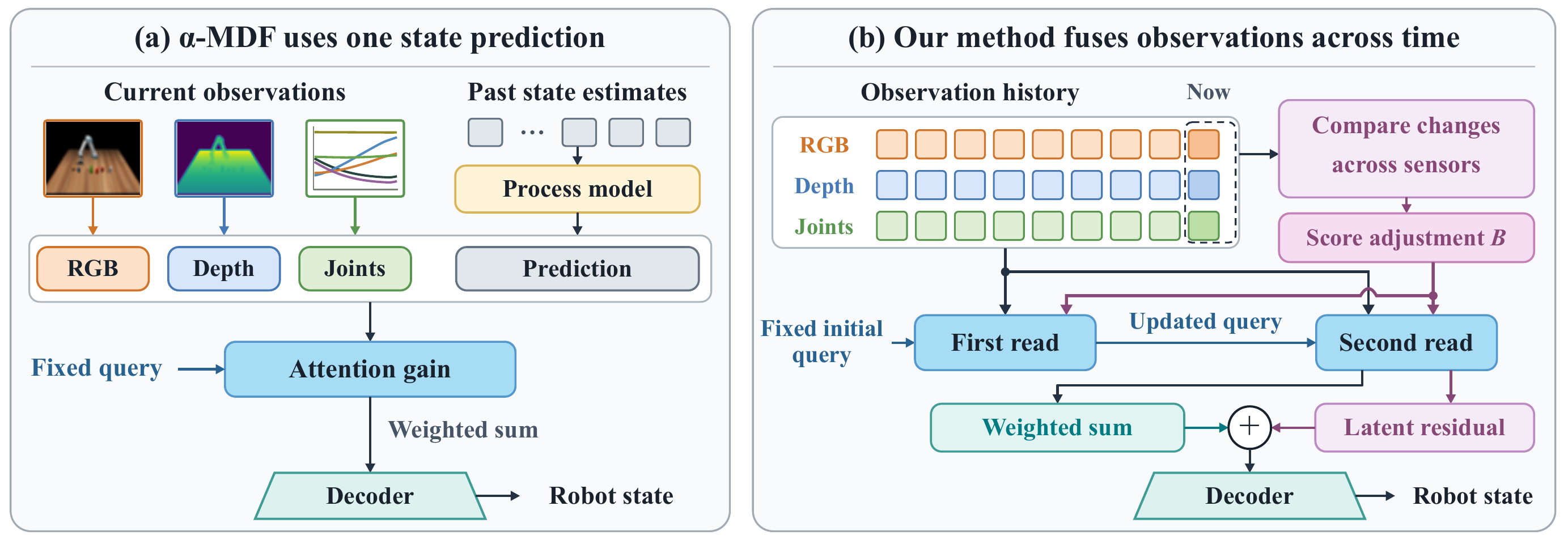}\\[-2pt]
\begingroup
\definecolor{basebar}{HTML}{617695}
\definecolor{newbar}{HTML}{008278}
\begin{tikzpicture}[x=.01\linewidth,y=1.1cm,font=\small\sffamily]
\node[font=\small\sffamily\bfseries] at (29,2.49) {End-effector MAE per coordinate (cm)};
\fill[basebar] (62,2.42) rectangle (65,2.56);
\node[anchor=west] at (65,2.49) {$\alpha$-MDF};
\fill[newbar] (80,2.42) rectangle (83,2.56);
\node[anchor=west] at (83,2.49) {Ours};
\foreach \x/\name in {3/{(c) Simulation},51/{(d) Berkeley replay}}{
\begin{scope}[shift={(\x,0)}]
\fill[blue!35!black] (1,1.87) rectangle (46,2.28);
\node[white,font=\small\sffamily\bfseries] at (23.5,2.075) {\name};
\foreach \y in {0,0.5,1.0,1.5}{
\draw[black!18] (7,\y)--(46,\y);
\node[anchor=east,font=\footnotesize\sffamily] at (7,\y) {\y};
}
\node at (16,-.24) {Normal};
\node at (36,-.24) {Single fault};
\end{scope}}
\foreach \x/\a/\b in {19/0.2276/0.1830,39/0.8619/0.2084,67/0.5592/0.4078,87/1.5645/0.4589}{
\fill[basebar] (\x-7,0) rectangle (\x-.8,\a);
\fill[newbar] (\x+.8,0) rectangle (\x+7,\b);
\node[above,font=\scriptsize\sffamily,inner sep=1pt] at (\x-4,\a) {\a};
\node[above,font=\scriptsize\sffamily,inner sep=1pt] at (\x+4,\b) {\b};
}
\end{tikzpicture}
\endgroup

\captionof{figure}{\textbf{History-guided sensor fusion.} (a) \mdf{} fuses current observations with a process prediction. (b) Our estimator uses comparisons across sensors and time to adjust attention over stored features. (c, d) Mean absolute error per end-effector coordinate. Single-sensor results average 24 tests per dataset. Normal simulation results use set A. Each fixed \mdf{} checkpoint is compared with the mean of three runs of our method.}\label{fig:overview}
\end{center}

\clearpage

\section{Introduction}
In one simulated UR5 trajectory, the end effector moved 18.9~cm while a frozen RGB stream continued to show the arm in its initial pose. The same sequence of images would have been consistent with a stationary arm. Depth and joint readings help distinguish these cases because they reveal motion that the RGB stream no longer captures. How can evidence from one sensor change the weight assigned to an observation from another sensor?

Robot state estimation typically relies on complementary observations from multiple sensors, including proprioceptive measurements from joint encoders and external visual observations from RGB and depth cameras \cite{r1,r2}. We treat RGB images, depth maps and joint readings as three observation streams. A missing reading can be masked. A frozen or delayed reading, by contrast, may arrive on time and look plausible. Fault augmentation can expose an estimator to such failures during training \cite{r5}, while detection and repair can limit their effect at inference \cite{r6,r18}. Both approaches face a challenge when a stationary scene and a frozen image look alike.

The multimodal filter \mdf{} \cite{r1} uses a process model to predict the current state from past state estimates. Its attention gain (AG) module then computes a weighted combination of the prediction and current observations. This design compresses past readings into a single prediction, making individual observations inaccessible to the fusion module. Moreover, within a fixed-query attention head with independent keys and fixed score offsets, changing the joint evidence leaves the weight ratio of two unchanged visual observations fixed (Section~\ref{sec:ratio}).

Our estimator gives observation history two roles. Past readings remain available for fusion, and their relationships with other readings help determine the attention scores. For example, an RGB image may imply a pose closer to an earlier joint reading than to the current one. We use this discrepancy to adjust the scores of sensor--time pairs before combining their features (Figure~\ref{fig:overview}).

\subsection*{Contributions}
\begin{enumerate}[itemsep=3pt]
\item \textbf{History-guided scoring.} We use discrepancies between current and past joint-angle estimates across sensors to adjust attention scores for individual sensor--time pairs.
\item \textbf{Controlled comparison.} With the same observation memory and decoder, adding cross-sensor comparisons to within-sensor features reduces end-effector MAE by 38.4\% across 24 simulated single-sensor tests.
\item \textbf{Evaluation across fault conditions.} We evaluate the estimator on simulated and recorded UR5 trajectories, identify simultaneous freezes as a failure mode, and test separately trained adapters on three other attention architectures.
\end{enumerate}

\section{Related work}
\sub{Sensor faults and observation repair}
A missing sensor removes information. A faulty sensor that continues to transmit can introduce evidence for the wrong state. SelectFusion \cite{r6} addresses this distinction in odometry and localization by learning soft or hard masks over features. Its tests include noise, occlusion, missing inputs and temporal misalignment. MetaBEV \cite{r3} studies sensor loss and corruption in camera and LiDAR perception. Zhang et al.\ \cite{r16} learn a shared representation for forecasting when modalities are missing.

ModDrop randomly removes input channels during training \cite{r5}. Evidence-Gated Regularization weights training losses according to sensor relevance in vision--language--action policies \cite{r17}. These strategies change the training signal. At inference, Detect, Reject, Correct \cite{r18} uses reconstruction error to identify unreliable sensors and estimates a joint representation from the remaining ones. Altinses and Schwung \cite{r19} repair anomalous latent tokens using other tokens as context. ModalPatch \cite{r20} predicts replacement features from history during temporary modality loss. For delayed inputs, a central question is whether the system can recognize that a plausible reading describes an earlier state.

\sub{Temporal information in robot state estimation}
Kalman filtering propagates a state estimate and updates it with new measurements \cite{r7}. Differentiable filters learn parts of this computation. Prior work examines how to combine modalities \cite{r2}, train the filter \cite{r8} and learn an update gain under partially known dynamics \cite{r9}. In \mdf{} \cite{r1}, a learned process model supplies a prediction as one candidate for attention alongside the current sensor features. A prediction can be valuable when observations disappear. When a stream falls behind the others, the sequence of readings from that particular stream can also help locate the discrepancy.

\sub{Cross-sensor attention and feature correction}
Attention relates queries to keys and combines the corresponding values \cite{r11}. Perceiver \cite{r10} updates learned latent vectors by repeatedly reading its inputs. STEP \cite{r4} also uses two cross-attention blocks. It fuses depth and proprioception for locomotion and trains with cross-modal and next-state prediction. Boundary Feature Repair \cite{r21} keeps a detector frozen and learns residual corrections to individual camera and LiDAR features before fusion. In visible--thermal tracking, Huang et al. \cite{r22} use evidence of repetition and target visibility to regulate correction around a predicted target state. These studies share different parts of our design, including iterative reading, residual correction and the use of temporal cues.

In our estimator, each sensor provides a joint-angle estimate in a common coordinate system. Changes in agreement across time affect the scores assigned to individual observations, even before the first query update. The original encoded values remain available for fusion.

\section{Problem formulation and motivation}
\subsection{State estimation with unreliable observations}
At step $t$, let $x_t$ denote the robot state, $y_{m,t}$ the reading delivered by sensor $m$, and $v_{m,t}$ its availability flag. We seek an estimate $\hat x_t$ of the joint angles and end-effector position using only readings and flags up to $t$. When $v_{m,t}=0$, the estimator cannot use that reading. When $v_{m,t}=1$, the reading may still be noisy or out of date. The estimator receives no fault label, onset time or reference state at inference. We evaluate state error during normal operation, during a fault and immediately after recovery.

A state prediction and a record of past observations answer different questions. A prediction estimates where the arm should be now. A record of past observations can also reveal that the pose implied by the current camera frame agrees with an earlier joint reading. If prediction is the only route from previous steps to fusion, the fusion module cannot directly make this comparison or retrieve a specific pre-fault reading.

\sub{Relative attention weights within a fixed-query head}\label{sec:ratio}
Consider one latent coordinate and one attention head in a fusion module such as the AG in \mdf{} \cite{r1}. Let $q_0$ be the fixed query for this head of width $d_h$. For eligible candidates $i$ and $j$ with independently computed keys $k_i,k_j$ and optional input-independent offsets $p_i,p_j$, the common softmax denominator cancels \cite{r11}. Their weights satisfy
\begin{equation}\label{eq:ratio}
\log\frac{a_i}{a_j}=\frac{q_0^\top(k_i-k_j)}{\sqrt{d_h}}+p_i-p_j.
\end{equation}
Hold the RGB and depth keys fixed and change only the joint evidence. The joint observation can gain weight at the expense of both images, but the ratio of RGB to depth weight stays the same in this head. This restriction applies within a single head before head averaging. Contextual keys, a query computed from the observations, or an observation-dependent difference in scores can all change this behavior.

\section{Sensor fusion with observation history}
\begin{figure}[htbp]\centering\includegraphics[width=.95\linewidth]{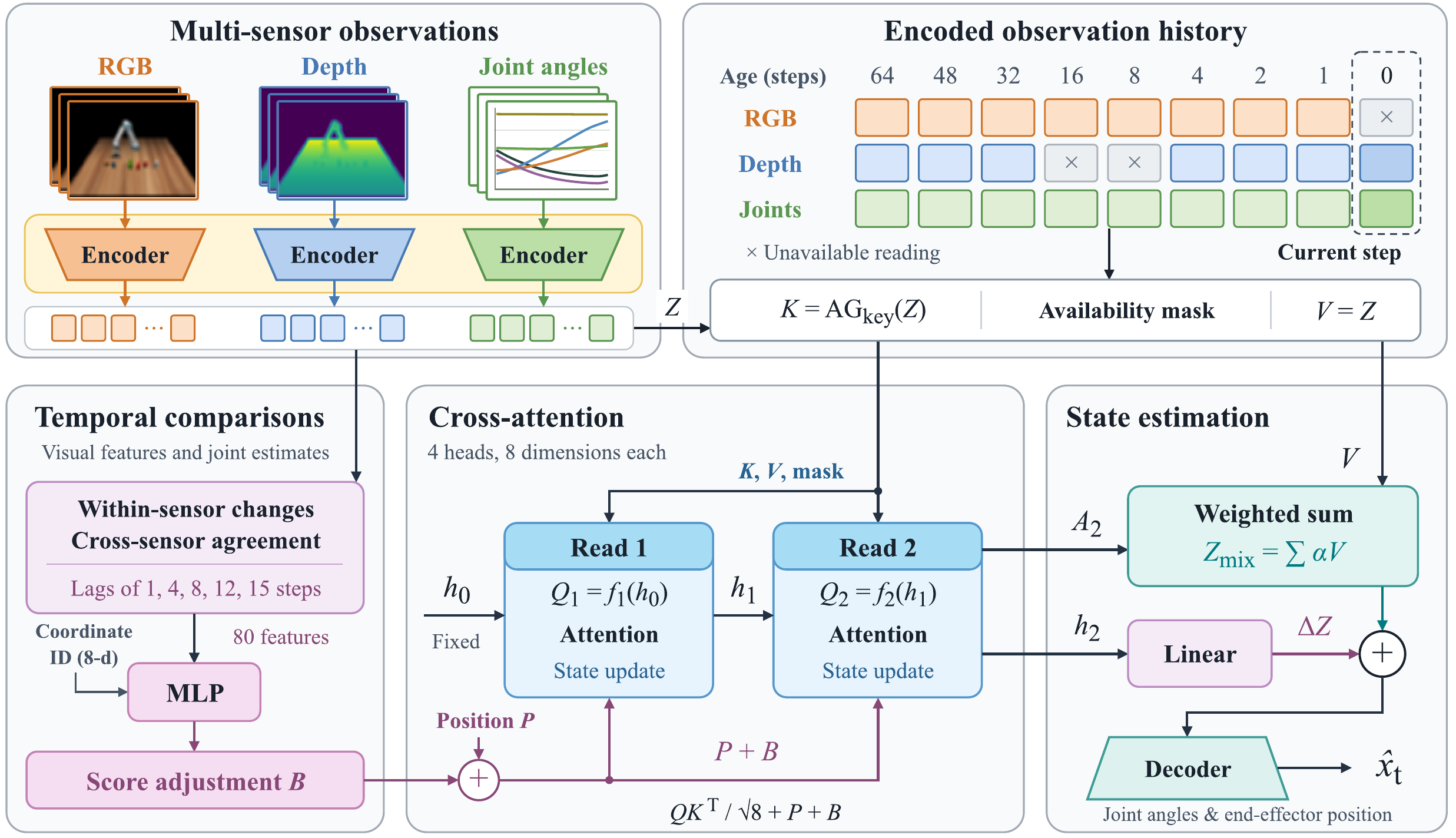}\caption{The two reads share keys $K$, values $V$, availability masks and score terms $P+B$. Read~1 updates the query. Read~2 produces weights $A_2$ and the state $h_2$ used for the latent residual $\Delta Z$. Inputs illustrate simulated UR5 trajectory 1604. Crosses mark example gaps.}\label{fig:architecture}\end{figure}

Observation history serves two purposes. Stored features provide candidate values for fusion, while comparisons across sensors and time determine how those candidates are scored. A 12-step comparison can indicate that the current RGB image is stale even though the image from 12 steps ago is not a candidate for fusion. Both attention blocks use the same candidate values and score adjustments. The first updates the query, and the second produces the fusion weights and a latent residual (Figure~\ref{fig:architecture}).

\subsection{Observation memory}
For each sensor $m$, a frozen encoder maps the reading at step $t$ to $Z_{m,t}\in\mathbb R^{D\times E}$. Each of the $D=256$ rows corresponds to one latent coordinate. The $E=32$ entries of a row are the values of that coordinate across the ensemble members used by the pretrained decoder.
We distinguish the memory offsets $\ell$ used for fusion from the comparison lags $k$ used for scoring.
\[
\begin{aligned}
\,\text{Memory offsets}\,&\quad \ell\in\{0,1,2,4,8,16,32,48,64\},\\
\,\text{Comparison lags}\,&\quad k\in\{1,4,8,12,15\}.
\end{aligned}
\]
Each of the three sensors therefore contributes up to nine candidates. A missing RGB frame at $t$ removes one candidate and leaves an available frame at $t-8$ eligible.

For row $d$, the value $V_{m,\ell,d}$ is the unmodified row $Z_{m,t-\ell,d}$. To form its key, we reuse the pretrained AG operations. We subtract the mean over ensemble members, add the pretrained sensor and coordinate embedding, apply layer normalization, and project the result with the frozen key projection. A reading is encoded once and its key and value are cached. The mask excludes unavailable entries and times before the start of the sequence. At least one eligible observation must remain.

During the simulated 64-step outage starting at step 64, the candidate at lag 64 always comes from steps 0--63, before the outage. The reported all-missing results in simulation therefore still use earlier observations. A cold start with no valid input or an outage that empties the memory falls outside this estimator’s defined operating range.

\subsection{Within-sensor and cross-sensor comparisons}
We apply the frozen decoder to each sensor separately to obtain a six-angle vector $r_{m,t}$. Write $d_1(a,b)=\|a-b\|_1/6$ for the mean absolute difference between two such vectors. For every ordered pair of distinct sensors $m,n$ and lag $k$, we compute
\[
d_1(r_{m,t},r_{n,t})-d_1(r_{m,t},r_{n,t-k}).
\]
A positive result means that sensor $m$ agrees more closely with the past of sensor $n$ than with its present. Reversing the pair tests the opposite direction. For each lag, the six ordered sensor pairs provide directional cues about temporal misalignment.

At each lag we also record three indicators of whether the present and past readings are both available, three within-sensor changes $d_1(r_{m,t},r_{m,t-k})$, and four changes in visual features. For each camera we pool two intermediate feature maps to $2\times2$, normalize each flattened vector to unit length and compute one minus the cosine similarity across time. We set unavailable comparisons to zero. Each lag contributes six cross-sensor differences, three availability indicators, three within-sensor changes and four visual changes, giving 80 features across five lags.

\subsection{Attention scores by sensor and time}
We apply $\operatorname{asinh}$ to each comparison feature and concatenate the result with an eight-dimensional learned embedding for coordinate $d$. A shared $88\to32\to32$ network with SiLU activations produces $u_{t,d}$. For head $h$, it predicts a sensor term $b$, a time coefficient vector $c$ shared across sensors and a separate time coefficient vector $w$ per sensor. Their sum gives the adjustment
\begin{equation}\label{eq:bias}
\begin{aligned}
B_{t,d,h,m,\ell}&=b_{d,h,m}(u_{t,d})+c_{d,h}(u_{t,d})^\top\phi(\ell)+w_{d,h,m}(u_{t,d})^\top\phi(\ell),\\
\phi(\ell)&=\left(\ell/64,\sqrt{\ell/64},\mathbf{1}_{\ell>0}\right)^\top .
\end{aligned}
\end{equation}
The first term changes the preference for one sensor across all times. The second controls the preference for recent observations across sensors. The third lets this preference depend on the sensor. For example, the model can favor current joint readings while retaining an earlier RGB image. We bound the first two sets of coefficients with $3\tanh(\cdot)$ and the third with $4\tanh(\cdot)$. Both blocks also use a learned position score $P_{h,m,\ell}=p_{h,m}^\top\phi(\ell)$. For a given sensor and offset, $P$ stays fixed across trajectories whereas $B$ depends on the observations.

In the first read, the log ratio in Eq.~\eqref{eq:ratio} gains the term $B_i-B_j$ when the fixed position scores are included in the offsets. For current RGB and depth observations, $\phi(0)=0$, so only the difference between the sensor terms remains. Joint motion can change that difference even when the two visual keys stay fixed. Comparing current and past RGB readings instead cancels the sensor term, leaving the shared and sensor-specific time terms.

Only the sum $c_{d,h}+w_{d,h,m}$ determines the dynamic time dependence. Adding a vector to $c$ and subtracting it from every $w_m$ leaves the scores unchanged within the coefficient bounds. We therefore interpret differences in the combined scores rather than assigning separate physical meanings to these coefficients.

\sub{Query update and latent residual correction}
The first block starts from $h_{0,d}$, the auxiliary query of the frozen AG after its original embedding, normalization and projection. Block $j$ projects $h_{j-1,d}$ into four heads of width eight. Both blocks use the same keys, values, score adjustments and mask. Their query projections and state updates have separate parameters. For $j\in\{1,2\}$, we compute
\begin{equation}\label{eq:read}
\begin{aligned}
s^{(j)}_{d,h,m,\ell}&=\frac{\big[(W_Q^{(j)}h_{j-1,d}+\beta_Q^{(j)})_h\big]^\top K_{m,\ell,d,h}}{\sqrt{8}}+P_{h,m,\ell}+B_{t,d,h,m,\ell},\\
a^{(j)}_{d,h,m,\ell}&=\operatorname{softmax}_{m,\ell}\big(s^{(j)}_{d,h,m,\ell}\big).
\end{aligned}
\end{equation}
We set masked scores to $-\infty$ before the softmax. Each head averages its eight-dimensional slices of the values with the resulting weights. The block concatenates the four outputs, projects them, adds the incoming state and applies layer normalization. A $32\to64\to32$ feed-forward network with GELU, a residual addition and a second layer normalization produce $h_{j,d}$. The first content query is fixed. The second depends on $h_{1,d}$ and therefore on the observations. We test an explicit initial query adjustment $\Delta Q$ only in the ablation in Section~\ref{sec:score}.

The second block has two outputs. Its attention weights decide which observations to combine. Its final state $h_{2,d}$ supplies a correction to that combination. Averaging the weights across heads gives a single coefficient for all ensemble members at coordinate $d$. The decoder receives
\begin{equation}\label{eq:latent}
\alpha_{d,m,\ell}=\tfrac14\sum_h a^{(2)}_{d,h,m,\ell},\qquad
Z_d^{\mathrm{out}}=\sum_{m,\ell}\alpha_{d,m,\ell}Z_{m,t-\ell,d}+W_R h_{2,d}+\beta_R.
\end{equation}
The weighted sum preserves the coordinate and ensemble structure used during pretraining. By itself, each coordinate vector must lie in the convex hull of the corresponding observation vectors. The residual $\Delta Z_d=W_Rh_{2,d}+\beta_R$ allows the decoder input to move outside that set. We initialize the projection and its bias to zero. The frozen decoder maps each ensemble member to a state and we average the 32 estimates. The deployed module adds 21,888 parameters.

\section{Experimental setup}
We estimate six joint angles and the three Cartesian coordinates of the robot's end effector from color images (RGB), depth images and joint measurements. Each step is one estimator update. For each comparison, all methods receive the same replayed trajectories with the same faults. We corrupt only the selected inputs and keep the reference states unchanged. We score normal operation, the fault interval and early recovery separately to distinguish robustness during a failure from the ability to recover afterward.
\subsection{Datasets and evaluation protocols}
\lead{Simulated UR5 trajectories}We used the UR5 manipulation task (Task 1) from the \mdf{} benchmark \cite{r1}. We trained the new fusion module on 48 trajectories and selected its checkpoint on 16 separate validation trajectories. Test set A contained 32 trajectories and covered 30 conditions. Test set B contained 32 different trajectories and repeated nine of those conditions. We count each combination of test set and condition once. The 39 tests thus comprise two tests without faults, 24 with one affected sensor (20 in A and four in B), and 13 with multiple affected sensors. Set B repeats the single-sensor tests for joint noise, RGB freeze and a 12-step delay of either visual stream.

We scored fault-free trajectories over steps 32 through 191. In each fault test, we injected the fault at step 64 and restored the input at step 128. We report error during the 64 affected steps separately from error during the first eight steps after recovery. This gives 37 recovery tests because the two fault-free tests have no recovery period.

\lead{Offline replay of recorded UR5 trajectories}We used the Berkeley AUTOLAB UR5 dataset \cite{r13,r14}. The official training split supplied 883 training and 13 validation trajectories. We evaluated 80 trajectories from the official test split and used 24 additional trajectories for the feature ablation. The two sets have disjoint trajectory identifiers. We used the additional set for a repeat evaluation of the feature ablation. We do not treat this repeat evaluation as an independent confirmation.

We sampled the recordings at 5~Hz. For a sequence of $T$ steps indexed from zero, we started the fault at $s=\max(13,\lfloor T/3\rfloor)$ and restored the input at $e=\min(s+24,T-8)$. We scored the fault over $s$ through $e-1$ and early recovery over $e$ through $e+7$. A 1.2~s delay corresponds to six steps. The standard training procedure included shorter delays of 0.4 and 0.8~s. The joint input and reference angles came from the same recording, with nominal measurement noise added to the input.

\subsection{Fault injection and input availability}
A test condition specifies which streams are affected, how their readings change and whether those readings remain available to the estimator. We replay each condition on every trajectory in the corresponding test set. In a single-sensor test, the other two streams continue normally. In a combined test, the specified faults start and end together. We never supply the fault type or onset time to the estimator.

\begin{figure}[htbp]\centering\includegraphics[width=.9\linewidth]{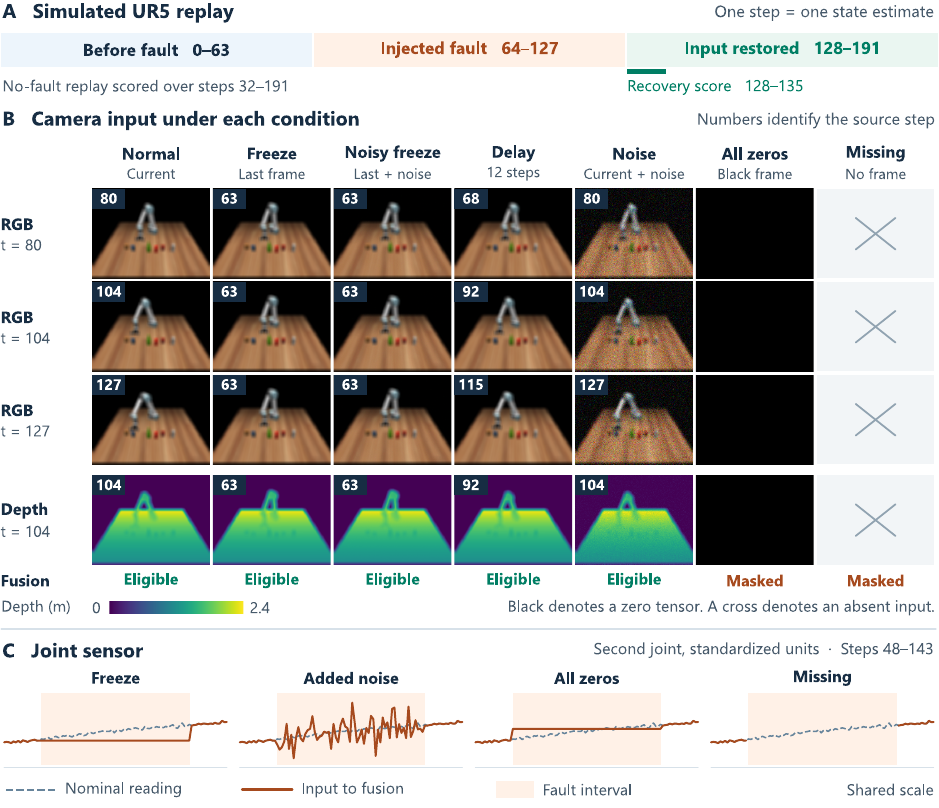}\caption{Fault injection on simulated UR5 trajectory 1604. (A) Replay timeline. (B) Numbers identify source frames. The eligibility labels apply to the simulation protocol, which masks all-zero camera frames. (C) A zero joint vector remains available. A gap in the solid line denotes exclusion. Noise is illustrative and uses the evaluation standard deviations.}\label{fig:fault}\end{figure}

\lead{Stale readings}Let $y_t$ denote the reading a sensor would normally deliver at step $t$, and let $s$ be the first affected step. A frozen sensor repeats $y_{s-1}$. A sensor delayed by $d$ steps delivers $y_{t-d}$. For example, at step 104 in Figure~\ref{fig:fault}, a frozen camera still returns frame 63, whereas a camera delayed by 12 steps returns frame 92. At step 127 they return frames 63 and 115, respectively. Both remain available for fusion.

\lead{Noise and noisy freeze}We added independent zero-mean Gaussian noise to the current reading or, for a noisy freeze, to a fresh copy of the last pre-fault reading at each step. Appendix~\ref{app:tests} gives the noise scales, clipping limits and full test inventory.

\lead{Missing and all-zero readings}A missing stream is explicitly marked unavailable at the affected steps. A zeroed stream delivers a tensor of zeros in the input coordinates. Thus a zero joint vector denotes the normalization mean and remains eligible for fusion. In the main simulation comparison, both methods reject all-zero camera frames. The mask applies only to the affected visual stream at that step. Earlier valid observations remain available to our model.

The 39 simulation tests include nine repeats on set B and count blank and missing images separately. The 38 Berkeley tests count each input and availability pattern once. We group rejected blank images with missing images and separately test all-zero images marked as available.

\sub{Evaluation metrics and uncertainty}\label{sec:metrics}
\lead{Reference models}For comparisons within \mdf{}, we used the \mdf{} checkpoint trained on its own dataset, at epoch 58 in simulation and epoch 64 on Berkeley. For simulation we also report a comparison against the original implementation that accepted all-zero images.

\lead{State estimation error}For trajectory $i$, let $T_i$ contain the steps in the evaluation interval. For each output group, $\hat x_{i,t,k}$ and $x_{i,t,k}$ denote the estimated and reference values of component $k$. We compute the mean absolute error (MAE) as
\[
 E_i^{(d)}=\frac{1}{d|T_i|}\sum_{t\in T_i}\sum_{k=1}^d|\hat x_{i,t,k}-x_{i,t,k}|.
\]
Joint MAE averages the six angle errors in degrees ($d=6$). End-effector MAE is the mean absolute error per Cartesian coordinate in centimeters ($d=3$). It measures coordinate-wise error, not Euclidean distance.

\lead{Averaging and relative reduction}Within each test we give each trajectory equal weight, regardless of its length. Within a group of tests we give each test equal weight. The percentage reduction is $R=100(E_{\mathrm{ref}}-E_{\mathrm{model}})/E_{\mathrm{ref}}$, computed from the group means. Positive values indicate lower error. The reference is \mdf{} in the main comparison and the corresponding frozen model in the adaptation experiments.

\lead{Joint criterion for a win}A test counts as a win if both MAEs decrease by more than 5\% and a loss if either increases by more than 5\%. All remaining outcomes are ties, including a large improvement in one metric with little change in the other. The threshold describes effect size, not statistical significance.

\lead{Uncertainty across trajectories}For the primary comparisons we resampled entire trajectories with replacement 10,000 times within each test set, keeping all conditions and methods paired. We first averaged the errors of the three fitted models for each trajectory and condition. In each replicate we recomputed the percentage reduction in mean MAE, retaining the 20:4 split of single-sensor tests between simulation sets A and B. The 2.5th and 97.5th percentiles quantify uncertainty over trajectories conditional on these fitted models. The three-seed standard deviations describe training variability separately.

\subsection{Training and comparison design}
We trained a separate fusion module on each dataset with the pretrained encoders and decoder frozen. In simulation, adaptation took 2,080 updates over 10 epochs. The scoring ablations shared feature layers from an earlier training run, whose 3,744 updates are excluded from the adaptation budget. We also repeated the feature comparison from fresh initialization. On Berkeley, the adapters started from fresh parameters.
Appendix~\ref{app:train} details initialization, sampling, validation and adaptation interfaces.

\lead{Training data and sensor repair}We kept the process model and retrained only the original AG. On the same 48 simulated trajectories we varied fault onset and duration to obtain 1$\times$, 2$\times$, 4$\times$ and 8$\times$ as many schedules. Each run saw 199,680 windows. A longer 8$\times$ run saw 1,597,440. Two further baselines used a detector fitted to fault-free training observations and tuned on validation data. It used only current and past readings. One baseline dropped flagged inputs. The other estimated replacements from a conditional covariance model, adding high-frequency detail from earlier trusted images for visual inputs. Both fed the resulting data to \mdf{}.

\lead{Controlled fusion ablations}To isolate how temporal comparisons affect attention, we held the observation memory, mask, position scores, decoder interface, initial predictions and training schedule fixed. We varied whether the comparisons adjusted the initial query, the attention scores, both or neither. We also compared the original filter, the filter with its prediction masked, a retrained AG, and a version of our model restricted to current readings on Berkeley. In a separate experiment we retrained all four combinations of one or two reads with or without the correction before decoding.

\lead{External baselines and adaptation}We compared task-specific implementations of Crossmodal EKF, SelectFusion Soft, Perceiver and the fusion block from STEP on identical test inputs \cite{r2,r4,r6,r10}. We also compared each selected model with its own modified version, keeping the underlying representation frozen. We transferred the score adjustment and output correction to attention models, including a locally trained lightweight gated-attention model. The EKF adaptation retained its recursive prediction and covariance updates.

\lead{Variation across training seeds}We fixed the splits and backbones and repeated fusion training with seeds 1, 2 and 3. We report the mean and sample standard deviation of the three run-level means. Unless explicitly reported by seed, counts and percentage changes use errors averaged across runs. The main model, feature comparisons, simulation scoring and readout ablations, 1$\times$ and 8$\times$ augmentation controls and four attention adaptations use three runs. The fresh initialization ablation resets the coordinate embeddings and feature network. The withheld-fault and stationary studies use individual fitted models. Their trajectory intervals do not measure training variability.
\FloatBarrier
\section{Results}
We first compare the complete estimator with \mdf{} and other baselines. We then hold the observation memory fixed to isolate the contribution of cross-sensor comparisons. The remaining experiments examine design choices, fault coverage, failure modes, adaptation and inference time.

\sub{Accuracy under normal operation and single-sensor faults}
Under fault-free conditions, our estimator had lower joint and end-effector MAEs than \mdf{} in all three runs. End-effector MAE fell by 19.6\% on simulation set A, 14.7\% on B and 27.1\% on Berkeley (Table~\ref{tab:ci}).

In each of three runs, joint and end-effector errors both fell by more than 5\% relative to \mdf{} in 23 of 24 simulated single-sensor tests and all 24 Berkeley single-sensor tests. Across 24 tests per dataset, mean end-effector MAE fell by 75.8\% in simulation and 70.7\% on Berkeley.
\begin{results}{ci}{MAE reduction (\%, $\uparrow$) relative to \mdf{}. Brackets give paired 95\% bootstrap intervals over trajectories. Each single-sensor row summarizes 24 tests.}{lrr}
Condition & Joint angles & End effector\\\midrule
Simulation A, normal & 20.0 [15.8, 24.1] & 19.6 [14.2, 25.2]\\
Simulation B, normal & 17.9 [13.1, 22.9] & 14.7 [10.5, 19.6]\\
Simulation, single fault & 76.9 [74.1, 79.3] & 75.8 [72.0, 79.1]\\
Berkeley, normal & 20.4 [17.9, 24.3] & 27.1 [22.9, 29.7]\\
Berkeley, single fault & 61.9 [58.3, 65.3] & 70.7 [65.3, 72.8]\\
\end{results}

\lead{Simulated UR5 trajectories}Across 24 single-sensor tests, end-effector MAE fell from 0.8619 to 0.2084 $\pm$ 0.0046~cm and joint MAE from 1.5160 to 0.3503 $\pm$ 0.0090 degrees. A frozen RGB camera illustrates the difference between an available reading and a useful one. The camera kept supplying images, yet the baseline error reached 2.6183~cm. Using the other streams and earlier observations reduced it to 0.2632~cm.
\begin{results}{sim}{Simulated UR5. The single-sensor mean includes 20 tests in A and four repeats in B. The all-missing condition is reported separately. Both methods reject all-zero images. Examples use set A. Ours averages three runs. EE denotes the end effector.}{lrrrrr}
\pairhead
Normal, set A & 0.4058 & 0.3247 & 0.2276 & 0.1830 & 19.6\\
Normal, set B & 0.4524 & 0.3716 & 0.2484 & 0.2118 & 14.7\\
\midrule
Depth missing & 0.3751 & 0.2949 & 0.2140 & 0.1661 & 22.4\\
RGB frozen & 4.2642 & 0.4400 & 2.6183 & 0.2632 & 89.9\\
Depth frozen & 2.7459 & 0.3744 & 1.6949 & 0.2259 & 86.7\\
RGB delayed by 12 steps & 1.7166 & 0.3695 & 0.9999 & 0.2190 & 78.1\\
Depth delayed by 12 steps & 1.2082 & 0.3324 & 0.7087 & 0.1920 & 72.9\\
RGB noise & 5.0700 & 0.3919 & 1.7705 & 0.2333 & 86.8\\
Joint noise & 0.3842 & 0.2824 & 0.2178 & 0.1621 & 25.6\\
All-zero RGB image & 0.4323 & 0.3552 & 0.2538 & 0.2134 & 15.9\\
All joint readings zero & 0.3647 & 0.3542 & 0.2069 & 0.2138 & $-$3.3\\
\midrule
\textbf{Single-sensor mean (24 tests)} & \textbf{1.5160} & \textbf{0.3503} & \textbf{0.8619} & \textbf{0.2084} & \textbf{75.8}\\
\midrule
All sensors missing & 16.6328 & 8.7114 & 10.9074 & 5.1518 & 52.8\\
\end{results}

\lead{Berkeley replay}Both metrics improved in every single-sensor condition across all three runs. Across these 24 conditions, end-effector MAE fell from 1.5645 to 0.4589 $\pm$ 0.0171~cm and joint MAE from 2.3200 to 0.8837 $\pm$ 0.0421 degrees. The improvements included noisy readings and delays longer than those used in training.
\begin{results}{berk}{Berkeley UR5 replay on 80 trajectories. The single-sensor mean includes all-zero camera frames marked as available. Recovery and simultaneous freezes are separate evaluations. Ours averages three runs. Negative reductions indicate higher error.}{lrrrrr}
\pairhead
Normal & 1.0324 & 0.8222 & 0.5592 & 0.4078 & 27.1\\
\midrule
RGB missing & 1.0789 & 0.9040 & 0.6397 & 0.5014 & 21.6\\
RGB frozen & 3.2682 & 0.9042 & 2.3485 & 0.4926 & 79.0\\
Depth frozen & 2.8455 & 0.8177 & 1.9876 & 0.4176 & 79.0\\
Depth delayed by 1.2 s & 1.9225 & 0.8232 & 1.2778 & 0.4227 & 66.9\\
RGB noise & 4.8048 & 0.9568 & 3.3296 & 0.5301 & 84.1\\
All-zero RGB, marked available & 8.4100 & 1.1629 & 6.7454 & 0.7220 & 89.3\\
\midrule
\textbf{Single-sensor mean (24 tests)} & \textbf{2.3200} & \textbf{0.8837} & \textbf{1.5645} & \textbf{0.4589} & \textbf{70.7}\\
\midrule
Single-sensor recovery (8 steps) & 0.9934 & 0.7799 & 0.5453 & 0.4209 & 22.8\\
Depth and joints frozen & 4.0642 & 6.3467 & 2.8030 & 4.5511 & $-$62.4\\
\end{results}

Tables~\ref{tab:sim} and~\ref{tab:berk} distinguish single-sensor results from simultaneous failures. Giving each of the 20 simulated single-sensor conditions equal weight after averaging repeats reduced end-effector MAE by 74.3\% relative to \mdf{}. Appendix~\ref{app:sens} reports run-level results, image screening and sensitivity analyses.

\sub{Comparison with other state estimators}
Our method had the lowest mean single-sensor error among the six estimators in Table~\ref{tab:others}. The closest alternative on this measure was Perceiver at 0.4866~cm, compared with 0.2084~cm for our method. The ranking depended on sensor availability. Crossmodal EKF achieved the lowest error during normal operation and when every sensor was missing. With a frozen RGB stream, its error rose to 3.1533~cm, compared with 0.2632~cm for our method.
\begin{results}{others}{Simulated UR5 end-effector MAE (cm). The mean covers 24 single-sensor tests. Normal operation, RGB freeze and all missing use set A. Wins and losses count outcomes for our method against each row across 39 tests, using both metrics (Section~\ref{sec:metrics}). Our row averages three runs.}{lrrrrrr}
Estimator & Normal & RGB freeze & Single-sensor mean & All missing & Wins & Losses\\\midrule
\mdf{} & 0.2276 & 2.6183 & 0.8619 & 10.9074 & 38 & 0\\
Crossmodal EKF & 0.1724 & 3.1533 & 0.8303 & 3.5110 & 23 & 11\\
SelectFusion Soft & 0.2674 & 1.7397 & 0.7148 & 5.5705 & 33 & 3\\
Perceiver & 0.2346 & 0.4284 & 0.4866 & 5.0468 & 33 & 3\\
STEP-style fusion & 0.2359 & 0.7666 & 0.4870 & 4.4960 & 33 & 6\\
Our method & 0.1830 & 0.2632 & 0.2084 & 5.1518 & --- & ---\\
\end{results}

\sub{Contribution of cross-sensor comparisons}
\lead{Access to earlier readings}Removing the process prediction alone did not improve accuracy. On Berkeley, masking it increased single-sensor end-effector MAE from 1.5645 to 1.5774~cm (Table~\ref{tab:hist}). Restricting two blocks to current readings gave 1.0524~cm. Adding past readings and temporal comparisons together reduced the error to 0.4589~cm. To distinguish these changes, we next compare feature sets while holding the memory fixed.
\begin{results}{hist}{Role of the process prediction and observation history on the 80 Berkeley trajectories. End-effector MAE (cm) covers normal operation, 24 single-sensor faults and the first eight steps after each fault. Only the last row averages three runs.}{lrrr}
Estimator & Normal & Single-sensor mean & Recovery\\\midrule
\mdf{} & 0.5592 & 1.5645 & 0.5453\\
Prediction masked & 0.5655 & 1.5774 & 0.5513\\
Retrained AG & 0.6398 & 1.3824 & 0.6410\\
Two blocks, current readings only & 0.5328 & 1.0524 & 0.5385\\
Two blocks with history (ours) & 0.4078 & 0.4589 & 0.4209\\
\end{results}

\lead{Comparing sensors}A camera can repeat a frame because the arm is still or because the stream has frozen. We tested what the other sensors contribute by retraining the score network with selected inputs set to zero throughout training and evaluation. All variants kept the 88 input dimensions, availability indicators, time features, memory, two reads and decoder correction. Within each seed they shared batches. The four variants in Table~\ref{tab:feat} vary only the comparison features available to the score network.
\begin{results}{feat}{Mean single-sensor end-effector MAE (cm) over three seeds. The first numeric column retains the score network and availability indicators. Both Berkeley sets share ablation checkpoints fitted separately from the main model.}{lrrrr}
Evaluation & Features zeroed & Within sensor & Across sensors & Both\\\midrule
Simulation, inherited & 0.7544 & 0.3384 & 0.2621 & 0.2084\\
Simulation, fresh & 0.7492 & 0.3602 & 0.2735 & 0.2209\\
Berkeley, 80 trajectories & 1.0187 & 0.6716 & 0.4777 & 0.4539\\
Berkeley, 24 trajectories & 0.9368 & 0.6297 & 0.4654 & 0.4419\\
\end{results}

Adding cross-sensor comparisons to within-sensor changes reduced position MAE by 0.1300~cm in simulation (paired 95\% interval 0.1125--0.1480). With fresh coordinate embeddings and feature MLP layers, the reduction was 0.1393~cm (0.1207--0.1581). The pretrained backbone stayed frozen. The fresh model reached 0.2209~cm compared with 0.7868~cm for the original AG given eight times the schedules and updates. Inheriting features helped, but the advantage persisted without those learned features.

The Berkeley ablation used separately fitted weights, yielding 0.4539~cm on 80 trajectories compared with 0.4589~cm in the main experiment. Adding cross-sensor comparisons reduced error by 0.2177~cm (0.1995--0.2368) on those 80 trajectories and by 0.1878~cm (0.1483--0.2260) on the separate 24 trajectories. We report the two evaluations separately.

\begin{figure}[htbp]\centering\includegraphics[width=.93\linewidth]{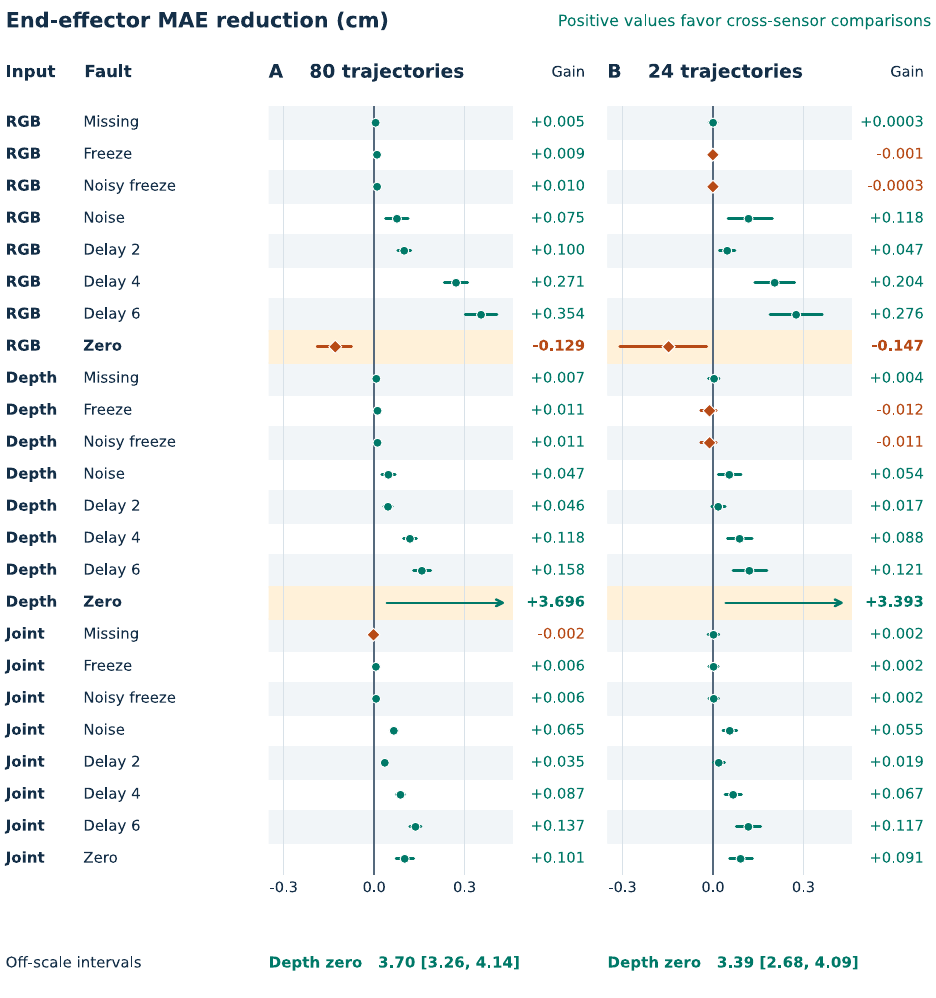}\caption{Incremental benefit of cross-sensor comparisons on Berkeley. Each point is MAE with within-sensor features alone minus MAE with both feature groups. Circles mark reductions and diamonds mark increases. Lines show pointwise paired 95\% bootstrap intervals over trajectories without multiplicity adjustment. Arrows refer to the values and intervals below the axes. Shading highlights zero camera frames retained as available. Delay is in steps at 5~Hz.}\label{fig:gain}\end{figure}

\lead{Differences across faults}Here the reference is the same fusion module trained without explicit cross-sensor comparisons. Adding those comparisons lowered end-effector MAE in 21 of 24 simulation tests and in 22 and 19 of the 24 tests on the two Berkeley sets. These counts use only the direction of the three-seed mean position difference.
On Berkeley, the incremental gains were generally larger for delays than for freezes (Figure~\ref{fig:gain}). All-zero depth frames marked as available accounted for about seven tenths and three quarters of the summed net improvement on the 80- and 24-trajectory sets, respectively. For all-zero RGB frames marked as available, error increased by 0.129 and 0.147~cm.

In a post hoc sensitivity analysis we removed the all-zero depth condition from both sets. Across the other 23 conditions, adding comparisons reduced MAE from 0.5189 to 0.4524~cm on 80 trajectories (12.8\%, paired 95\% interval for the absolute reduction 0.0563--0.0769~cm) and from 0.4885 to 0.4401~cm on 24 trajectories (9.9\%, 0.0289--0.0675~cm). These comparisons isolate the contribution of one feature group. The main comparison uses the original filter as its reference.

\sub{Score adjustment and latent correction}\label{sec:score}
\lead{Where comparisons enter attention} All four variants in Table~\ref{tab:score} received the same observations and temporal offsets. With no adjustment from temporal comparisons, mean single-sensor error was $0.7873\pm0.0078$~cm. Adjusting the initial query reduced it to $0.2702\pm0.0047$~cm. Adjusting scores directly reduced it to $0.2084\pm0.0046$~cm. The paired 95\% interval for the reduction from unadjusted attention to $B$ was 0.5393 to 0.6179~cm.

\begin{results}{score}{Simulation. All variants update the second query. Disabling $B$ and $\Delta Q$ removes both explicit adjustments. Delays are 12 steps in set A. The last two rows summarize end-effector MAE across 24 tests and three runs.}{llrrrr}
Condition & Metric &Neither $B$ nor $\Delta Q$&$\Delta Q$ only&$B$ only (ours)&Both\\\midrule
Normal & Joint ($^\circ$) & 0.3772 & 0.3571 & 0.3247 & 0.3215\\
 & End effector (cm) & 0.2080 & 0.1999 & 0.1830 & 0.1817\\
\midrule
RGB freeze & Joint ($^\circ$) & 2.5103 & 0.6582 & 0.4400 & 0.4454\\
 & End effector (cm) & 1.6533 & 0.3739 & 0.2632 & 0.2714\\
\midrule
RGB delay & Joint ($^\circ$) & 1.1385 & 0.5273 & 0.3695 & 0.3743\\
 & End effector (cm) & 0.7021 & 0.2926 & 0.2190 & 0.2234\\
\midrule
Depth delay & Joint ($^\circ$) & 1.6117 & 0.4585 & 0.3324 & 0.3385\\
 & End effector (cm) & 0.9761 & 0.2756 & 0.1920 & 0.1956\\
\midrule
24 tests & Mean (cm) & 0.7873 & 0.2702 & 0.2084 & 0.2081\\
 & Across-run SD & 0.0078 & 0.0047 & 0.0046 & 0.0033\\
\end{results}

We used the paired trajectory bootstrap from Section~\ref{sec:metrics} to compare the score-only model with each alternative. Relative to initial query adjustment alone, $B$ reduced end-effector MAE by 0.0618~cm (95\% interval for the reduction, 0.0523 to 0.0711~cm). Adding $\Delta Q$ to $B$ reduced the mean by only 0.0003~cm, with an interval spanning zero ($-0.0027$ to $0.0040$~cm). We apply $B$ in both reads and omit the explicit initial query adjustment $\Delta Q$. The second query still depends on the first read.

\lead{Number of reads and latent residual} We retrained all four variants in Table~\ref{tab:reads} with a compact output layer. At the same parameter count (15,456), one read with correction achieved 0.2054~cm versus 0.2207~cm for two reads without correction. With two reads, the correction also reduced error over the first eight recovery steps from 0.2303 to 0.2092~cm.

\begin{results}{reads}{Simulation. The two-read reference was retrained separately (0.2061~cm versus 0.2084~cm in the main experiment). Values are three-run means. The last column includes the sample SD. Counts of tests with either error more than 5\% above the first row, in row order, are 0, 28, 1 and 28 of 39. Recovery counts are 0, 37, 2 and 37 of 37.}{ccrrrrr}
&&Added &\multicolumn{2}{c}{Normal, set A}&\multicolumn{2}{c}{Single-sensor mean}\\
Reads&$\Delta Z$&parameters&Joint ($^\circ$)&EE (cm)&Joint ($^\circ$)&EE (cm)\\\midrule
2 & Yes & 21,888 & 0.3242 & 0.1825 & 0.3463 & 0.2061 $\pm$ 0.0011\\
2 & No & 15,456 & 0.3396 & 0.1933 & 0.3708 & 0.2207 $\pm$ 0.0006\\
1 & Yes & 15,456 & 0.3284 & 0.1839 & 0.3438 & 0.2054 $\pm$ 0.0016\\
1 & No & 9,024 & 0.3417 & 0.1942 & 0.3717 & 0.2214 $\pm$ 0.0007\\
\end{results}

With a latent residual, one read used 6,432 fewer parameters and yielded a similar mean to two reads (0.2054 versus 0.2061~cm). We retained two reads for specific joint faults and recovery. When the joint input was zeroed in A, two reads reduced joint MAE from 0.4070 to 0.3636 degrees and position MAE from 0.2493 to 0.2177~cm. Over the first eight steps after all inputs returned, position MAE fell from 0.2276 to 0.2144~cm in A and from 0.2394 to 0.2264~cm in B. One read yielded lower position error for depth freeze, noisy depth freeze and four-step depth delay in A. These are descriptive comparisons of three-seed means.

\sub{Fault coverage and input repair}
\lead{Varying fault timing}Changing the timing of faults had little effect on the original AG. Across three seeds, single-sensor end-effector MAE was 0.7862 $\pm$ 0.0005~cm with the original schedule count and 0.7878 $\pm$ 0.0018~cm with eight times as many schedules (Table~\ref{tab:aug}). Even after eight times as many updates, the AG reached 0.7868 $\pm$ 0.0031~cm. Our model reached 0.2084~cm after 2,080 adaptation updates. This comparison varies exposure to fault schedules on the same trajectories. The history module had prior training, so the update counts cannot establish a total training cost advantage.

\begin{figure}[htbp]\centering\includegraphics[width=.9\linewidth]{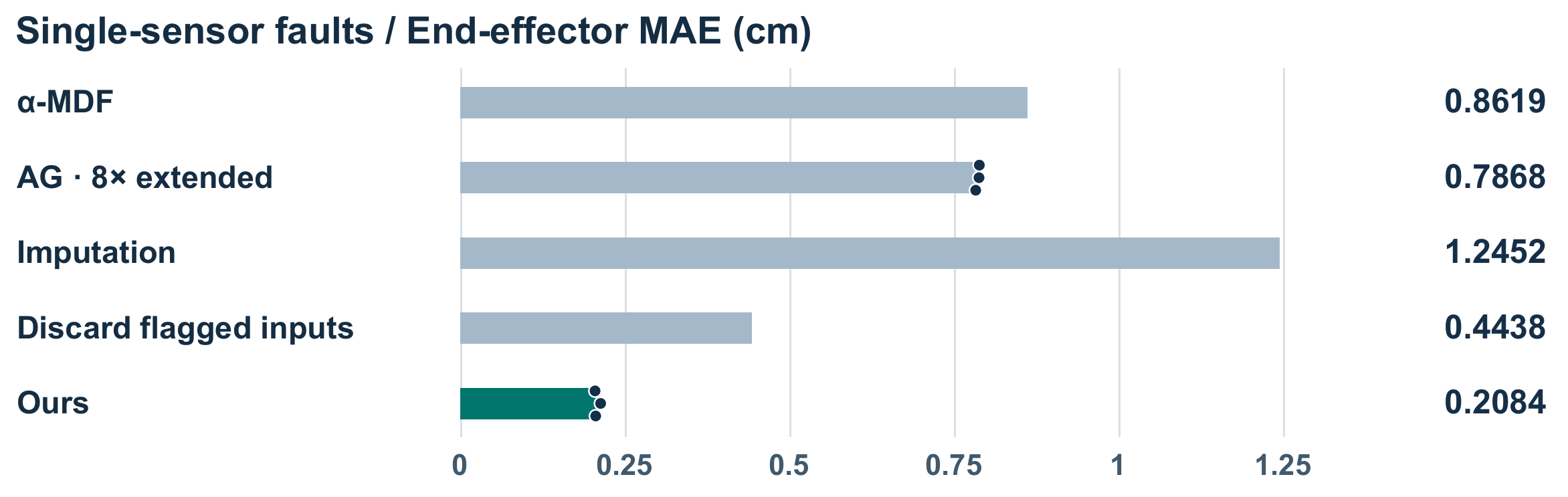}\caption{End-effector MAE across 24 simulated single-sensor tests. Dots indicate runs for the extended AG and our model. Both repair methods used the same detector. The 2,080 adaptation updates exclude 3,744 earlier updates used to train shared features.}\label{fig:repair}\end{figure}

\lead{Detection and repair}The detector used by both repair baselines flagged 1,571 of 2,048 frozen RGB frames but none of the 2,048 frames delayed by 12 steps. For this delay, both imputation and discarding left the error at 0.9999~cm. Figure~\ref{fig:repair} compares these strategies across all single-sensor tests.

\lead{Withholding fault types}In this separate single-seed study, we trained both fusion modules on normal readings and explicitly missing inputs only. On Berkeley, our method reduced the equal-weight mean across four withheld fault groups from 1.2846 to 1.1266~cm relative to the retrained AG (Table~\ref{tab:withheld}). Error fell for freeze, delay and depth drift. Added noise increased the mean error by 8.0\%. A rise of 18.5\% for noisy RGB outweighed reductions of 18.1\% for depth and 27.5\% for joint readings. The AG used the frozen filter’s predictions during training and its own estimates during replay. This change in its history inputs may also affect the gap.
\begin{results}{withheld}{Berkeley, one seed. Both models trained on normal and missing inputs only. $N$ counts trajectories. The last two columns show the end-effector MAE reduction relative to the retrained AG and the paired 95\% interval for AG minus ours (cm). The four fault groups have equal weight.}{lrrrrrrr}
&&\multicolumn{2}{c}{Joint ($^\circ$)}&\multicolumn{2}{c}{EE (cm)}& Reduction &95\% interval\\
Test &$N$&AG&Ours&AG&Ours&(\%) $\uparrow$&(cm)\\\midrule
Normal & 80 & 1.0101 & 0.7937 & 0.5460 & 0.3977 & 27.2 & [0.1371,~0.1599]\\
Natural pauses & 59 & 1.2204 & 0.9708 & 0.6194 & 0.4785 & 22.8 & [0.1195,~0.1629]\\
Freeze & 80 & 2.5949 & 1.9874 & 1.7875 & 1.3015 & 27.2 & [0.4419,~0.5276]\\
Delay (1.2 s) & 80 & 1.7714 & 1.6175 & 1.1461 & 1.0250 & 10.6 & [0.1004,~0.1421]\\
Added noise & 80 & 2.5477 & 2.6662 & 1.6717 & 1.8063 & $-$8.0 & [$-$0.1795,~$-$0.0947]\\
Depth drift to 5~cm & 80 & 0.9701 & 0.7416 & 0.5330 & 0.3734 & 30.0 & [0.1400,~0.1789]\\
Four-fault mean & 80 & 1.9710 & 1.7532 & 1.2846 & 1.1266 & 12.3 & [0.1381,~0.1769]\\
First 8 recovery steps & 80 & 0.9655 & 0.7394 & 0.5508 & 0.4023 & 27.0 & [0.1255,~0.1709]\\
\end{results}
For seed 1, training the proposed model with the usual range of faults brought the same four-group mean down to 0.4427~cm. This contrasts with the small effect of varying fault timing in Table~\ref{tab:aug}. Covering a wider range of sensor behavior during training can still matter even when adding more schedules for familiar faults yields little improvement.

\sub{Simultaneous faults and early recovery}
\lead{Simultaneous freezes}When two streams freeze together, they may agree on an outdated pose. On Berkeley, 31 of 38 conditions improved on both metrics, two stayed within tolerance and five regressed. All five involved multiple faults. The number of regressions was six, three and four in the individual runs. Simultaneous depth and joint freezes increased mean end-effector error by 62.4\%. In simulation, losing every sensor left 5.1518~cm of error on set A. Once reliable observations leave memory, the estimator has no process model to propagate the state.

The three sensor pairs showed the same pattern (Table~\ref{tab:multi}). Every two-stream freeze increased end-effector error in every run. By contrast, when both cameras were missing and the joint readings were noisy, changes ranged from $-$5.3\% to +45.9\%. Agreement between stale streams offers a plausible explanation for the repeated failures, although the errors alone cannot establish which observations the model trusted.
\begin{results}{multi}{Berkeley UR5. End-effector MAE reduction (\%) relative to \mdf{} when two streams freeze together. Negative values favor \mdf{}.}{lrrr}
Frozen streams & Seed 1 & Seed 2 & Seed 3\\\midrule
RGB and depth & $-$12.6 & $-$10.2 & $-$6.8\\
RGB and joints & $-$33.7 & $-$34.0 & $-$37.9\\
Depth and joints & $-$61.1 & $-$64.8 & $-$61.2\\
\end{results}

\lead{Natural pauses and prolonged identical inputs}In a separate simulation analysis, error during natural pauses on 25 trajectories fell from 0.2443 to 0.2025~cm. During motion on 20 trajectories, the new estimator kept error under RGB freeze at 0.2031~cm compared with 1.9965~cm for the baseline. Adding slight noise to each repeated frame gave 0.2037~cm. Exact repetition of image pixels was therefore unnecessary for that gain.

The result changed when we held all three inputs and the reference state constant for 64 steps on 32 trajectories. Error rose from 0.1725 to 0.8403~cm. This artificial stress test lies outside the 39 simulation tests. It shows that success during brief natural pauses does not extend to prolonged identical inputs. Our measurements evaluate state estimates. They do not establish a calibrated probability of sensor failure.

\lead{Early recovery}After a single sensor recovered, mean end-effector error over the next eight steps fell by 12.7\% in simulation and 22.8\% on the Berkeley dataset. These figures measure early accuracy rather than the time required to regain normal accuracy.

\sub{Adaptation across fusion architectures}
For each architecture and dataset we froze the underlying representation and trained a separate adapter. These experiments test whether the design can be reused when fitted on target data. We did not transfer weights between datasets.

Across the four model--dataset pairs in Table~\ref{tab:adapt}, the reduction in mean single-sensor end-effector MAE ranged from 6.8\% to 31.2\%. All twelve runs improved the mean relative to the corresponding frozen baseline. Simulated Perceiver reached 0.4493, 0.4512 and 0.4601~cm across runs, compared with 0.4866~cm before adaptation. Figure~\ref{fig:adapt} in the appendix shows the individual Berkeley runs.
\begin{results}{adapt}{End-effector MAE (cm) before and after adaptation. Each reduction (\%) uses the unmodified model in the same row as reference. Simulation uses set A for normal operation and A+B for single faults. Berkeley uses 80 trajectories. Adapted results average three runs.}{lrrrrrr}
&\multicolumn{3}{c}{Normal operation}&\multicolumn{3}{c}{Single-sensor mean}\\\cmidrule(lr){2-4}\cmidrule(lr){5-7}
Model & Before & After & Reduction & Before & After & Reduction\\\midrule
Sim. Perceiver & 0.2346 & 0.1960 & 16.4 & 0.4866 & 0.4536 & 6.8\\
Sim. STEP-style fusion & 0.2359 & 0.2007 & 14.9 & 0.4870 & 0.3993 & 18.0\\
Berkeley Perceiver & 0.8346 & 0.5860 & 29.8 & 1.4723 & 1.0136 & 31.2\\
Berkeley gated & 0.9859 & 0.7711 & 21.8 & 1.7037 & 1.3431 & 21.2\\
\end{results}

The EKF adaptation retained its recursive prediction and covariance update. Its normal error on set A rose from 0.1721 to 0.2514~cm. This paired replay used a separate baseline run (0.1721~cm versus 0.1724~cm in Table~\ref{tab:others}). The gains on attention models therefore do not establish a comparable benefit for a recursive filter.

\subsection{Inference time}
We timed one estimate at a time on an NVIDIA A800, including encoding, cache updates, fusion, decoding and returning the estimate to the CPU. With functioning sensors, median latency in simulation was 16.68~ms for \mdf{} and 16.73~ms for an independently trained model with the same deployed architecture. The corresponding 95th percentiles were 17.17 and 17.37~ms over 960 updates. This run started from preprocessed inputs. On Berkeley, timing included image preprocessing from memory. Over 266 updates, the median fell from 30.23 to 26.33~ms and the 95th percentile from 32.07 to 27.95~ms. Both tests excluded disk and sensor I/O. We compare times only within each setup.

\FloatBarrier

\section{Discussion}
\sub{When does history help?}
Masking the process prediction alone slightly increased error on Berkeley. Our design retains individual observations instead of relying on a single prediction. When the lagged estimate of one stream agrees with the current estimate of another, the difference from their current agreement can provide evidence of a delay. The controlled comparison in Table~\ref{tab:feat} shows that this information reduces average error even when the available observation memory is unchanged.

Two frozen streams can agree about a past pose. Such agreement could explain why simultaneous freezes were challenging, although the measured errors alone cannot establish which observations the model trusted. The prolonged stationary test also shows that repeated inputs can degrade performance even when the reference pose is constant. A parallel process model might help when useful observations leave memory. Whether it would improve this estimator remains open.

\subsection{Scope of the evidence}
Both datasets use UR5 arms. We injected faults during replay of real motion on Berkeley, where joint inputs and reference angles share a source. Three runs quantify sensitivity to fusion training with a fixed backbone. Variation across pretrained backbones, physical failures and robot families remains unmeasured.

The same test conditions informed earlier design comparisons. Repeating training on fixed splits assesses sensitivity to the training seed. A prospective evaluation on new trajectories would test the resulting design independently of those comparisons.

\lead{Evaluation records}The evaluation comprises 77 main tests and 74 recovery tests. For the main comparison, trajectory errors were averaged over seeds. For the feature ablation, we averaged per-seed trajectory errors over fitted models before paired resampling within each split.

\section{Conclusion}
We studied how observation history can guide sensor fusion when a robot receives plausible but outdated measurements. Across simulated and recorded UR5 trajectories, our estimator reduced joint-angle and end-effector errors under fault-free operation and on average across single-sensor faults. With the observation memory held fixed, explicit cross-sensor comparisons further reduced mean position error. On Berkeley, the benefit was particularly apparent for delayed streams. When two streams froze together, however, the estimator consistently produced larger position errors than \mdf{}. A remaining challenge is to distinguish agreement about the current state from agreement about an earlier one.

\clearpage
\appendix
\section{Training and reproducibility details}\label{app:train}
\subsection{Initialization, sampling and checkpoint selection}
\lead{Training the fusion module}We froze the pretrained encoders and decoder. In simulation we trained the new module for 10 epochs (2,080 updates) with AdamW \cite{r15}, learning rate $4\times10^{-4}$, $\epsilon=10^{-8}$ and batch size 96. We used features from stages 2 and 3 of the ResNet-18 visual encoders \cite{r12}. We trained a new fusion module for each dataset without transferring weights between datasets.

\lead{Initialization and budget}The simulation scoring ablations inherited compatible feature layers from a common history network trained on the same 48 training trajectories and selected on the same 16 validation trajectories. That earlier run used 3,744 updates over 18 epochs and supplied its epoch-15 checkpoint. We initialized the dynamic output layers to zero and set the initial score offset for past readings to $-$3. We verified identical initial predictions on a validation subset. The 2,080 updates count only the subsequent training stage. They exclude the earlier history training and backbone pretraining. Berkeley adapters started from fresh parameters.

\lead{Training samples}For seed 1, the simulation training schedule comprised 199,680 sampled windows, including 21,120 without an injected fault. Faults included missing readings, noise, freezes and delays of four or eight steps. For the Berkeley dataset, each epoch used two normal replays and three randomly selected single-sensor fault segments per training trajectory. Normal replays contributed all steps after a 12-step warm-up. Fault segments contributed only the affected steps.

For the Berkeley dataset, we used AdamW at $10^{-3}$ with up to 48 samples per batch and a smooth L1 loss on normalized state predictions. We prioritized checkpoints meeting the normal-accuracy criterion on validation data and selected epochs 3, 13 and 7 for seeds 1, 2 and 3, respectively.

\lead{Loss scaling and validation criteria}In simulation we summed group-mean smooth L1 losses for joint angles, end-effector coordinates and the auxiliary seventh output with weights 1, 1 and 0.05. Residuals were scaled by training reference RMSE by condition and group, with a floor of 0.003 and a cap of eight times the normal scale. For checkpoint selection we preferred models whose two normal validation errors were at most 105\% of the reference. We weighted baseline-relative joint and position errors equally within each group and used weights 0.36, 0.405, 0.135 and 0.10 for normal operation, ordinary faults, recovery and severe faults. On Berkeley we normalized by the fault-free reference and weighted normal and remaining validation conditions 0.4 and 0.6. After at least six epochs, training stopped after three epochs without a 1\% improvement in the mean validation score across variants.

The stopping rule determines when training ends. Checkpoint selection can retain an earlier epoch. For example, Berkeley seed 1 used the weights from epoch 3 although validation continued beyond that epoch.

\sub{Withheld-fault training}
On Berkeley we trained two fusion modules using identical windows, 80\% with functioning sensors and 20\% with declared missing inputs. Both retained the nominal joint noise. We excluded freeze, delay, additional noise and depth drift from training and model selection. In this additional test, depth drift increased linearly from 0 to 5~cm over the fault interval, leaving zero pixels unchanged. The depth input remained available. We identified stationary segments in normal recordings by requiring all six joint angles to change by at most 0.5$^\circ$ per step for at least three consecutive steps. One model updated the original AG and kept its process prediction. The other learned the proposed fusion rule. The AG control used predictions from the frozen original filter during training and its own estimates during test replay.

Both runs used AdamW with a learning rate of $10^{-3}$, batches of up to 24 windows and a smooth L1 loss on normalized states. Each ran for 10 epochs, totaling 44,150 updates and 1,059,600 supervised windows. We first required both fault-free validation errors to stay within 5\% of the baseline or improve. We then ranked checkpoints using a prespecified score on normal and missing inputs. Both runs selected epoch 7. Each test began with the recorded warm-up sequence.

\sub{Adaptation interfaces}
For simulated Perceiver and STEP-style fusion, we trained each adapter for 20 epochs. We broadcast each sensor--time bias over the tokens of that observation in both reads and added a learned residual to the final hidden state before the frozen output layer. Berkeley Perceiver likewise applies the correction before pooling its latent tokens. In gated attention we add the projected second-read state to the fused feature before the original prediction head. These tests transfer the design and fit its parameters separately on each backbone.

\section{Fault parameters and test inventory}\label{app:tests}
\lead{Noise scales}In RGB, depth and joint order, the noise standard deviations were (0.10, 0.05, 1.0) in simulation and (0.10, 0.05, 0.30) on Berkeley. For a noisy freeze they were (1/255, 0.002) for the two simulated cameras and (1/255, 0.002, 0.02) on Berkeley. RGB intensities range from 0 to 1, depth is in meters and joint readings are standardized. After adding noise, we clipped RGB to [0, 1] and depth to [0, 30] m in simulation or [0, 10] m on Berkeley. Even without faults, joint inputs include Gaussian measurement noise with standard deviation 0.1 in standardized units.
\begin{results}{tests}{Test conditions by dataset. R, D and J denote RGB, depth and joint readings. Parentheses count tests. Delays are in estimator steps. Simulation B repeats nine conditions from A.}{p{.255\linewidth}p{.223\linewidth}p{.14\linewidth}p{.248\linewidth}}
Intervention & Simulation A & Simulation B & Berkeley\\\midrule
Normal operation&1&1&1\\
Missing&R, D, J (3)&---&R, D, J (3)\\
Freeze&R, D, J (3)&R (1)&R, D, J (3)\\
Noisy freeze&R, D (2)&---&R, D, J (3)\\
Added noise&R, D, J (3)&J (1)&R, D, J (3)\\
All zeros&R, D, J (3)&---&R, D, J (3)\\
Delay&R, D at 4, 8, 12 (6)&R, D at 12 (2)&R, D, J at 2, 4, 6 (9)\\\midrule
Two streams missing&RD, RJ, DJ (3)&RD (1)&RD, RJ, DJ (3)\\
Two streams frozen&RD (1)&RD (1)&RD, RJ, DJ (3)\\
Two zero images&RD (1)&---&RD (1)\\
All missing&RDJ (1)&RDJ (1)&RDJ (1)\\
Both cameras missing, J affected&Noise, freeze, zeros (3)&Noise (1)&Noise, freeze, zeros (3)\\
One camera missing, other frozen&---&---&Either camera missing (2)\\\midrule
\textbf{Total tests}&\textbf{30}&\textbf{9}&\textbf{38}\\
\end{results}

\section{Run-level results and sensitivity checks}\label{app:sens}
\lead{Variation across training runs}For seeds 1, 2 and 3, mean end-effector MAE across the 24 single-sensor tests was 0.2053, 0.2137 and 0.2062~cm in simulation and 0.4762, 0.4420 and 0.4583~cm on Berkeley, respectively. The corresponding fixed baselines were 0.8619 and 1.5645~cm.

In each run, 38 of 39 simulation tests met the joint criterion for a win. The remaining test was a tie. When all joint inputs were zero, joint MAE fell by 2.9\% and end-effector MAE rose by 3.3\%. Using three-run means, end-effector MAE fell by more than 50\% in 16 tests, more than 30\% in 24 and more than 10\% in 37. These counts are cumulative.

\lead{Effect of image screening}On set A, an all-zero RGB image produced 3.7764~cm of error in the original implementation. Rejecting that image reduced the baseline to 0.2538~cm. With the same check, our model reached 0.2134~cm. We attribute only this last difference to changing the estimator. After excluding both all-zero image conditions, the end-effector MAE reduction was 76.0\% across the 18 remaining simulation tests in set A alone.

\lead{Condition-balanced analysis across sets A and B}Four of the 20 single-sensor conditions in simulation set A also occur in B. We averaged the two set means for each repeated condition before giving the 20 conditions equal weight. Joint and position MAE fell by 75.9\% and 74.3\%, respectively (paired 95\% intervals 72.8--78.4\% and 70.0--77.9\%). We then excluded the two all-zero image tests because the visual check rejects them like missing frames. Across the remaining 18 conditions the reductions were 77.5\% and 75.9\%. Both analyses used the same fitted models and paired trajectory resampling as the primary comparison.

\lead{Sensitivity to large improvements}We performed two post hoc checks against \mdf{}. First, in each dataset we ranked the 24 single-sensor tests by the absolute decrease in end-effector MAE and removed the four largest decreases. Across the remaining 20 tests, mean end-effector MAE still fell by 63.8\% in simulation and 59.6\% on Berkeley. Joint MAE fell by 64.0\% and 49.3\%, respectively. This selection deliberately removes favorable outcomes and serves as a sensitivity check.

Second, we excluded both Berkeley tests in which an all-zero camera frame remained marked as available. Across the remaining 22 tests, end-effector MAE fell from 1.2403 to 0.4435~cm, a 64.2\% reduction (paired 95\% interval 61.4--66.9\%). Joint MAE fell from 1.9091 to 0.8670 degrees, a 54.6\% reduction (50.6--58.5\%). Both checks reuse the fitted models and leave the primary test inventory unchanged.

\sub{Fault schedules and adaptation runs}
\begin{results}{aug}{Simulated UR5 end-effector MAE (cm). Multipliers count fault schedules on the same 48 trajectories. The $2\times$ and $4\times$ rows use seed 1. Other rows average three runs. The 2,080 adaptation updates exclude 3,744 earlier updates used to train the shared features.}{lrrrr}
Fusion module & Updates & Normal A & Normal B & Single-sensor mean\\\midrule
AG, 1$\times$ & 2,080 & 0.2413 & 0.2620 & 0.7862\\
AG, 2$\times$ & 2,080 & 0.2420 & 0.2625 & 0.7876\\
AG, 4$\times$ & 2,080 & 0.2425 & 0.2632 & 0.7874\\
AG, 8$\times$ & 2,080 & 0.2419 & 0.2627 & 0.7878\\
AG, 8$\times$ (long run) & 16,640 & 0.2390 & 0.2601 & 0.7868\\
Our method & 2,080 & 0.1830 & 0.2118 & 0.2084\\
\end{results}
\begin{figure}[htbp]\centering\includegraphics[width=.92\linewidth]{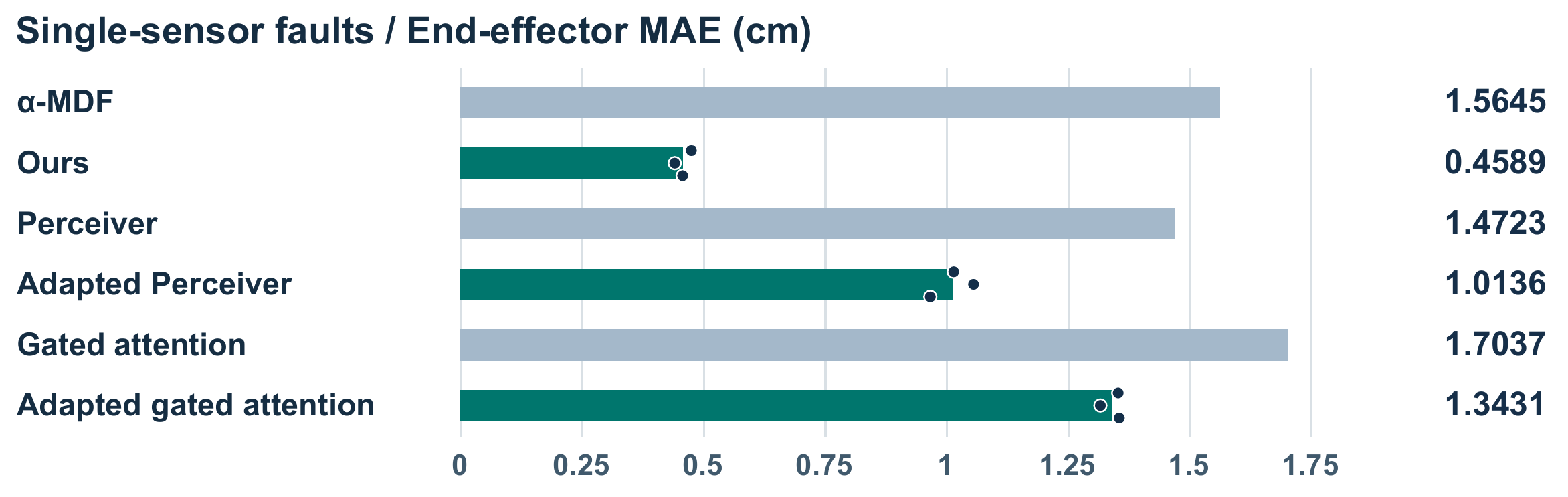}\caption{Berkeley end-effector MAE over 24 single-sensor conditions. Dots show individual adaptation runs against the frozen baselines in gray. Vertical offsets separate overlapping dots. Lower MAE is better.}\label{fig:adapt}\end{figure}

\FloatBarrier

\end{document}